\documentclass{article}

\usepackage{microtype}
\usepackage{graphicx}
\usepackage{subfigure}
\usepackage{booktabs}
\usepackage{hyperref}

\usepackage[accepted]{icml2027}

\makeatletter
\renewcommand{\Notice@String}{\textit{Preprint. \today.}\\This work will be submitted to the IEEE for possible publication. Copyright may be transferred without notice, after which this version may no longer be accessible. 
The full source code will be publicly released upon acceptance.
}
\makeatother

\icmltitlerunning{JevSched: Empowering Pre-trained System One Models to Solve Shop Scheduling Problems}

\usepackage[utf8]{inputenc}
\usepackage[T1]{fontenc}
\usepackage{amsmath}
\usepackage{amssymb}
\usepackage{amsfonts}
\usepackage{mathtools}
\usepackage{amsthm}
\usepackage{nicefrac}
\usepackage{comment}
\usepackage{anyfontsize}
\usepackage{url}
\usepackage{xcolor}
\usepackage{multirow}
\usepackage[capitalize,noabbrev]{cleveref}

\definecolor{customGreen}{RGB}{0,139,69}

\providecommand{\Require}{\REQUIRE}
\providecommand{\Ensure}{\ENSURE}
\providecommand{\State}{\STATE}
\providecommand{\If}{\IF}

\providecommand{\Else}{\ELSE}
\providecommand{\EndIf}{\ENDIF}
\providecommand{\For}{\FOR}

\providecommand{\EndFor}{\ENDFOR}
\providecommand{\While}{\WHILE}
\providecommand{\EndWhile}{\ENDWHILE}

\begin{document}

\twocolumn[
\icmltitle{JevSched: Empowering Pre-trained System One Models to \\ Solve Shop Scheduling Problems}

\icmlsetsymbol{corresponding}{*}
\begin{icmlauthorlist}
\icmlauthor{Litao Zhang}{fzu}
\icmlauthor{Rongkai Wang}{fzu,corresponding}
\icmlauthor{Ziyi Lu}{fzu}
\icmlauthor{Ruinan Xia}{uol}
\icmlauthor{Hanlin Cai}{uoc}
\icmlauthor{Zhezhuang Xu}{fzu}
\icmlauthor{Shibo He}{zju}
\end{icmlauthorlist}

\icmlaffiliation{fzu}{
School of Electrical Engineering and Automation, Fuzhou University, Fuzhou 350108, Fujian, China}
\icmlaffiliation{uol}{School of Computer Science and Informatics, University of Liverpool, Liverpool L69 3DR, U.K.}
\icmlaffiliation{uoc}{Department of Engineering, University of Cambridge, Cambridge CB3 0FA, U.K.}
\icmlaffiliation{zju}{
State Key Laboratory of Industrial Control Technology, Zhejiang University, Hangzhou 310027, Zhejiang, China}

\icmlcorrespondingauthor{Rongkai Wang}{\texttt{rk\_wang@fzu.edu.cn}}

\icmlkeywords{System One Models, Large Language Models, Jev, Job Shop Scheduling, Flexible Job Shop Scheduling, Distributed Flexible Job Shop Scheduling, Disjunctive Graph, Monte Carlo Tree Search}

\vskip 0.3in
]

\printAffiliationsAndNotice{}

\begin{abstract}
Shop scheduling involves sequential decisions under complex precedence and resource constraints. Pre-trained System One (Sys-1) models assign probabilities to candidate actions, yet their potential for high-quality scheduling without task-specific training remains underexplored. We propose JevSched, a unified framework for job shop scheduling (JSP), flexible job shop scheduling (FJSP), and distributed flexible job shop scheduling (DFJSP). It converts disjunctive graph states into structured prompts, enabling a pre-trained Sys-1 model to evaluate feasible operations, machine assignments, and factory allocations. Top-K candidate evaluation links model preferences to final schedule quality through heuristic completion, while feedback-guided iterative search (FGIS) and localized Monte Carlo tree search (MCTS) further refine scheduling decisions. Across standard benchmarks, JevSched achieves the lowest average gaps to state-of-the-art (SOTA) solutions among the compared heuristic, learning-based, and LLM-based methods. Evaluations with eight Sys-1 models on JSP further demonstrate the framework's compatibility with different model backbones at low inference costs. Our code will be available at \url{https://github.com/wobudaoa/JevSched-release}.
\end{abstract}

\section{Introduction}

Production scheduling is a fundamental optimization problem in intelligent manufacturing, aiming to allocate operations and resources while satisfying precedence constraints and resource limitations. As manufacturing evolves toward high-mix, low-volume, and flexible production, scheduling problems exhibit more complicated decision structures. Job shop scheduling (JSP), flexible job shop scheduling (FJSP), and distributed flexible job shop scheduling (DFJSP) involve increasingly diverse decisions, including operation sequencing, machine assignment, and inter-factory job allocation. Making effective sequential decisions under complex constraints therefore remains a central challenge in production scheduling.

\begin{figure}
    \centering
    \includegraphics[trim=2pt 2pt 2pt 2pt, clip, width=\linewidth]{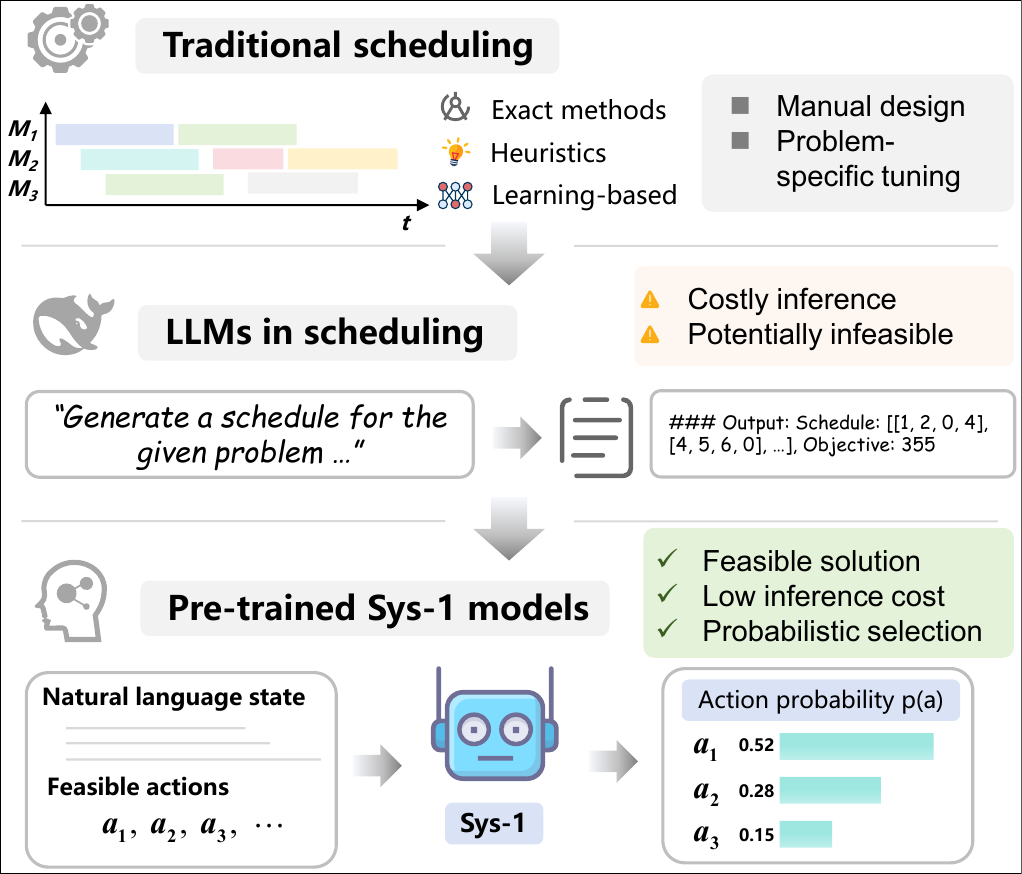}
    \caption {Comparison of scheduling methods and decision interfaces.}
    \label{fig:overview}\par
    \vspace{-20pt}
\end{figure}

Shop scheduling methods mainly include exact methods, heuristics, and learning-based policies, as shown in Fig.~\ref{fig:overview}. Traditional methods rely on manually designed priority rules or problem-specific search procedures, whereas learning-based approaches typically require task-specific data and training. Large language models (LLMs) have recently introduced new scheduling opportunities, particularly through natural-language-based schedule generation. However, generative LLMs face substantial inference costs due to autoregressive generation, as well as feasibility and output reliability challenges. This raises a key question: how can we directly harness pre-trained models for sequential scheduling without costly text generation or task-specific training?

Recently emerging System One (Sys-1) models, such as Jev~\cite{almeida2026jev}, take natural-language states and feasible actions as input and directly output selection probabilities, enabling low-cost decision-making without text generation. However, these probabilities reflect preferences among available actions rather than the quality of the resulting complete schedule, particularly its makespan. Therefore, translating Sys-1 probabilities into high-quality schedules remains an open issue. To the best of our knowledge, the application of Sys-1 models to shop scheduling has not yet been explored.

To bridge this gap, we propose \textbf{JevSched}, a unified framework that uses pre-trained Sys-1 models to construct and improve schedules for JSP, FJSP, and DFJSP without task-specific training. JevSched combines structured scheduling prompts, probability-guided candidate evaluation, and iterative search to exploit model preferences in sequential scheduling. We evaluate its effectiveness across three scheduling problems and examine its compatibility with eight Sys-1 models on JSP. Our contributions are summarized as follows:
\begin{itemize}
    \item We propose \textbf{JevSched}, the first unified training-free framework that enables pre-trained Sys-1 models to guide scheduling decisions across JSP, FJSP, and DFJSP.
    
    \item We design compact scheduling prompts that translate disjunctive graph states, critical-path bounds, and resource constraints into structured natural language representations for Sys-1 decision-making.
    
    \item We develop a probability-guided scheduling mechanism that combines Top-K evaluation, feedback-guided iterative search (FGIS), and local Monte Carlo tree search (MCTS) to exploit Sys-1 decision preferences and improve schedule quality.
    
    \item We conduct extensive evaluations on three heterogeneous scheduling problems and eight Sys-1 models. Tests on Jev-1.13.0 achieve better average performance than several state-of-the-art methods across problems.
\end{itemize}
\section{Related Work}

\subsection{Traditional and Learning-Based Scheduling}

JSP, FJSP, and DFJSP have been extensively studied using exact algorithms, dispatching rules, and metaheuristics \cite{jain1999deterministic,dauzere2024flexible,duan2023distributed, de2010improved}. Exact methods provide optimality guarantees when solved to completion, while heuristic approaches offer practical alternatives for larger problems. Critical-path tabu search \cite{nowicki1996fast,mastrolilli2000effective} and MCTS-based methods \cite{boveroux2025investigating,kemmerling2024solving} further exploit scheduling structure to improve existing solutions. Nevertheless, as highlighted in Fig.~\ref{fig:overview}, the efficacy of these conventional techniques is often bottlenecked by manual design, heavily relying on human expertise.

Deep reinforcement learning (DRL) instead learns sequential scheduling policies from environment interactions, spanning graph-based dispatching for JSP \cite{zhang2020learning}, joint operation-machine selection for FJSP \cite{song2022flexible,wang2024end}, and compact Transformer policies in ReSched \cite{xiao2026resched}. However, these policies require extensive task-specific training and often need retraining when problem structures or constraints shift.

\subsection{Large Language Models for Scheduling}

LLMs have been applied to scheduling either via direct schedule generation through supervised fine-tuning \cite{abgaryan2024llms}, rule distillation \cite{yang2025leveraging}, or reinforcement learning in LLMCoSolver \cite{jiang2026large}, or by assisting mathematical and solver formulations in CoRe \cite{peng2026core} and IMA-LLM \cite{yan2026industrial}. However, direct generation typically relies on task-specific training, while studies on schedule interpretation \cite{powell2025generating} and SCHEDBench \cite{sharma2026schedbench} reveal persistent difficulties in maintaining structural and numerical constraint faithfulness during text generation. This motivates JevSched's decoupled interface, where the scheduling environment strictly enforces feasibility and a pre-trained Sys-1 model directly evaluates explicitly enumerated candidate actions without generating text.

\subsection{Sys-1 Models for Decision-Making}

Prior research has investigated discrete decision probabilities in Sys-1 models  \cite{deusser2026evaluating}, evaluated their capabilities in interactive environments \cite{chen2026system1}, and explored extracting decision probabilities from pre-trained language models \cite{geuter2026releasing}. Sys-1 models have also been applied to expert routing  \cite{wang2026jev}, evidence judgment \cite{cao2026searchjev}, and reinforcement learning policy guidance \cite{ma2026can}.

Applying Sys-1 models to combinatorial scheduling nevertheless poses unique structural challenges. 
Existing studies have reported limitations in probability calibration \cite{deusser2026evaluating,shankaranarayana2026beyond}, sensitivity to candidate ordering and composition \cite{li2026fast,huang2026consider,li2026jeva}, and difficulties in multi-step decision-making \cite{chen2026system1, yang2026graphdecisionbench}. Interaction overhead has also been observed in repeated model use \cite{ling2026faster}. These findings are relevant to scheduling, where each decision changes resource availability and the feasible actions at subsequent steps.

In shop scheduling, where each action alters downstream machine availability and critical paths, local preferences alone do not directly measure long horizon makespan impact. Motivated by these observations, JevSched pairs graph-derived state representations with probability-guided lookahead and search to translate local Sys-1 preferences into high-quality global schedules, evaluating complete solutions by makespan across JSP, FJSP, and DFJSP without additional task-specific training.

\section{Scheduling as Sequential Decision-Making}

\subsection{Shop Scheduling Problems}

We consider the JSP, FJSP, and DFJSP, all aiming to minimize makespan under operation precedence and machine capacity constraints. Let $\mathcal{J}=\{J_1,\ldots,J_n\}$ be the jobs and $\mathcal{F}=\{F_1,\ldots,F_q\}$ the factories, with machine sets $\mathcal{M}^{(f)}$ and $\mathcal{M}=\bigcup_{f=1}^{q}\mathcal{M}^{(f)}$. JSP and FJSP have $q=1$. Each job $J_j$ comprises operations $\mathcal{O}_j$, with $\mathcal{O}=\bigcup_j\mathcal{O}_j$. The precedence set $\mathcal{P}$ contains $(u,v)$ when $u$ must precede $v$. Each operation $o$ has eligible machines $\mathcal{M}_o\subseteq\mathcal{M}$ and processing time $p_{o,k}>0$ on machine $k$.

In JSP, each operation has a fixed machine. FJSP permits alternative eligible machines. DFJSP adds factory allocation: all operations of job $J_j$ must use machines in one factory $F_{f_j}$, so $m_o\in\mathcal{M}_o\cap\mathcal{M}^{(f_j)}$ for $o\in\mathcal{O}_j$. Let $m_o$, $s_o$, and $c_o=s_o+p_{o,m_o}$ denote the assigned machine, start time, and completion time. A feasible nonpreemptive schedule requires each operation to start after its predecessors finish, prevents simultaneous processing on the same machine, and preserves factory assignments. Assuming initially available machines, its objective is
\begin{equation}
    \label{eq:min_cmax}
    \min C_{\max}=\min\max_{o\in\mathcal{O}}c_o.
\end{equation}

\subsection{Unified Scheduling Representation}
\label{sec:3.2-unified}

We represent all three problems using an operation-based disjunctive graph $G=(V,E_p,E_c)$, where $V=\mathcal{O}$, $E_p$ encodes job precedence, and $E_c$ represents machine conflicts and established processing orders. Machine eligibility, processing times, and factory membership are maintained as additional resource information. As scheduling proceeds, machine assignments and processing orders are progressively determined, while unscheduled operations retain their feasible alternatives.

\subsection{Sequential Decision Formulation}

Scheduling is formulated as a finite sequence of feasible operation-machine decisions. At step $t$, state $x_t$ contains the partial schedule, scheduled operation set $\mathcal{O}_t$, machine availability, and factory assignments. Each action $a_t=(o,k)$ selects an unscheduled operation and a machine $M_k$ from
\begin{equation}
\label{eq:a_xt}
    \mathcal{A}(x_t) = \left\{ (o,k) \;\middle|\;
    \begin{aligned}
        & o \in \mathcal{O} \setminus \mathcal{O}_t, \\
        & \operatorname{Pred}(o) \subseteq \mathcal{O}_t, \\
        & M_k \in \mathcal{M}_o(x_t)
    \end{aligned}
    \right\},
\end{equation}
where $\operatorname{Pred}(o)$ denotes operation predecessors and $\mathcal{M}_o(x_t)$ the machines currently eligible for $o$. Each ready operation has a predetermined machine in JSP, may admit several eligible machines in FJSP, and fixes its job's factory assignment upon the first scheduled operation in DFJSP.

After selecting an action, the environment determines a feasible processing interval and updates the state through $x_{t+1}=T(x_t,a_t)$. This transition incorporates the operation into the partial schedule and updates machine availability and factory assignments while preserving feasibility. Since feasibility is enforced by the environment, a decision model only needs to compare the currently feasible alternatives. With $N=|\mathcal{O}|$, a sequence $\tau=(a_0,\ldots,a_{N-1})$ yields a complete schedule, giving
\begin{equation}
\label{eq:min_cmax_st}
\begin{aligned}
    \min_{\tau}\quad & C_{\max}(x_N)\\
    \text{s.t.}\quad & a_t\in\mathcal{A}(x_t),\quad
    x_{t+1}=T(x_t,a_t),\\
    & t=0,\ldots,N-1.
\end{aligned}
\end{equation}
This unified formulation also applies when a search procedure revisits an existing partial schedule and explores different feasible continuations. Because each decision alters subsequent machine availability and remaining choices, JevSched uses this common interface to combine pre-trained local action preferences with complete schedule evaluation and search for long horizon optimization.
\section{Sys-1-Guided Scheduling}

\begin{figure*}
    \centering
    \includegraphics[trim=2pt 2pt 2pt 2pt, clip, width=\linewidth]{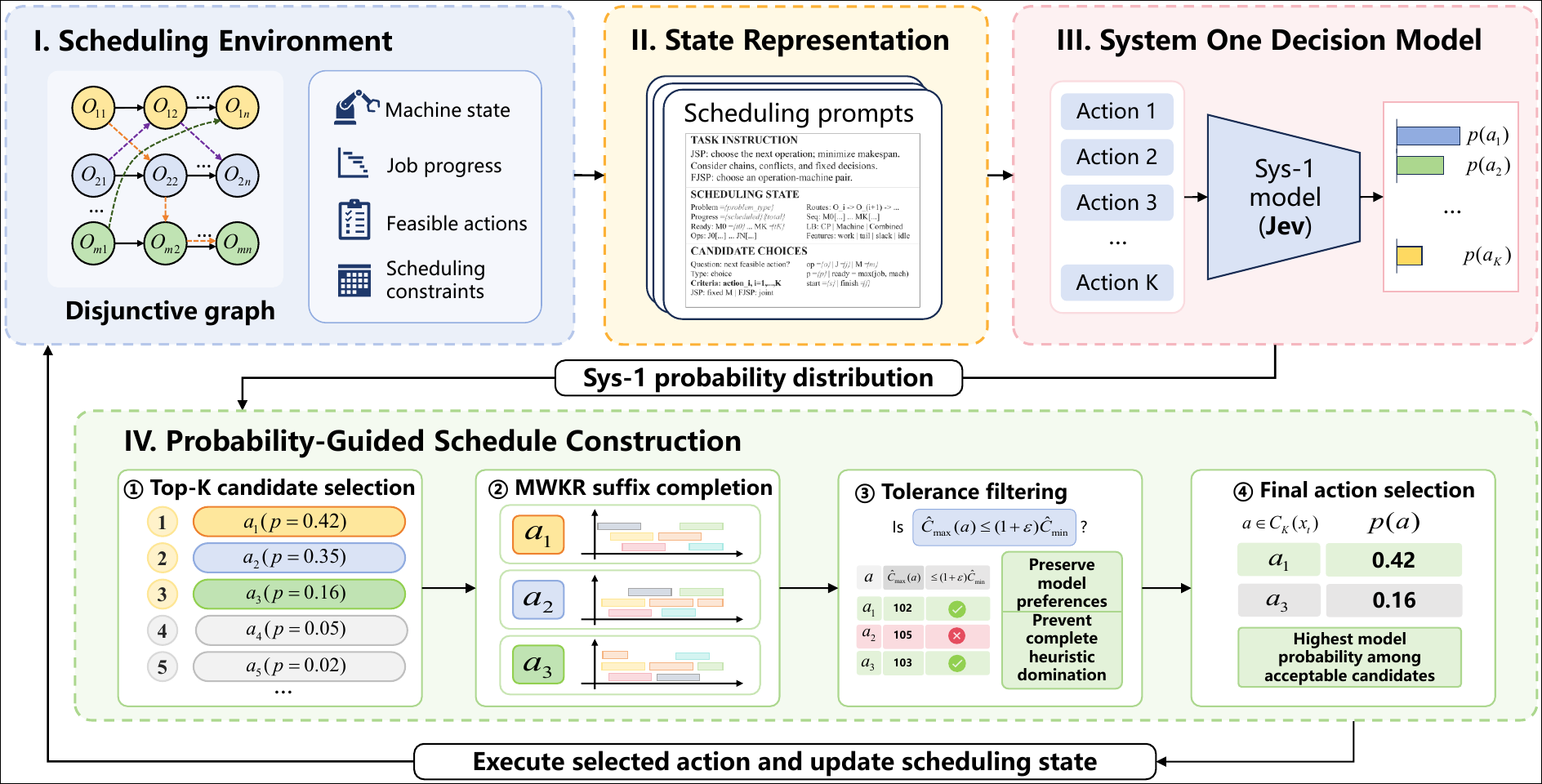}
    \caption{The core decision-making architecture of JevSched.}
    \label{fig:framework}
\end{figure*}

The central challenge is that Sys-1 action probabilities reflect local preferences at each decision step, not the quality of the resulting complete schedule. As shown in Fig.~\ref{fig:framework}, JevSched addresses this through three mechanisms. First, the disjunctive graph state is converted into a structured natural-language prompt that exposes job progress, machine availability, critical-path bounds, and resource conflicts, giving the model the scheduling context needed to form meaningful preferences over candidate actions in Section~\ref{sec:4.1-scheduling-state}. Second, Top-K candidate evaluation links these preferences to final makespan by completing each top-ranked action with a heuristic suffix and applying a tolerance filter that retains model preferences among candidates with comparable rollout quality in Section~\ref{sec:4.2-probabilistic}. Third, FGIS with localized MCTS refines decisions across rounds by embedding completed schedule outcomes back into the prompt context and exploring alternative continuations at selected branching positions in Section~\ref{sec:4.3-sys-1-guided}. 

\subsection{Scheduling State and Decision Construction}
\label{sec:4.1-scheduling-state}

JevSched converts the disjunctive graph into a compact textual state containing job progress, operation dependencies, machine availability, processing sequences, and remaining operations. Workload estimates, operation routes, and critical path information are incorporated to support decisions with downstream consequences. The representation is adapted to the decision requirements of each problem:

\begin{itemize}
    \item \textbf{JSP.} Since machine assignments are fixed, the prompt emphasizes operation priority, remaining job workload, machine contention, and downstream precedence chains to guide operation sequencing.

    \item \textbf{FJSP.} Because decisions involve joint operation and machine selection, the prompt incorporates timing and load features, including earliest feasible start times, estimated completion times, machine workloads, and duration regret across alternative machines.

    \item \textbf{DFJSP.} To capture multi-factory resource distribution and whole-job factory commitment, the prompt adds factory-level workload, intra-factory machine status, and remaining processing paths, enabling the model to evaluate both factory allocation and machine assignment under the same decision interface.
\end{itemize}

\subsection{Probabilistic Decision-Making with Sys-1 Models}
\label{sec:4.2-probabilistic}

JevSched guides scheduling decisions using action probabilities produced by a pre-trained Sys-1 model (such as Jev). Given the textual representation $d(x_t)$ of the current scheduling state and a candidate action set $\mathcal{C}(x_t)\subseteq\mathcal{A}(x_t)$, the model evaluates the available alternatives and outputs a conditional probability distribution:
\begin{equation}
    \label{eq:pi_theta}
    \pi_\theta(a\mid d(x_t),\mathcal{C}(x_t)),
    \quad a\in\mathcal{C}(x_t),
\end{equation}
where $\theta$ denotes the fixed parameters of the pre-trained model. This distribution expresses the model's relative preferences among candidate actions, conditioned on the scheduling state and the available choices. The scheduling environment executes the selected action and updates the state, allowing the model to construct complete feasible schedules through sequential decisions.

Top-K candidate evaluation therefore links probabilities to makespan.
Let $p_t(a)$ denote the probability used to rank candidate action $a$ at decision step $t$. At ordinary decisions, $p_t(a)=\pi_\theta(a\mid d(x_t),\mathcal C(x_t))$ as defined in (\ref{eq:pi_theta}). At a refinement branch evaluated by localized MCTS, $p_t(a)=p_{\mathrm{fuse}}(x_t,a)$ as defined in (\ref{eq:p_fuse}). The $K$ candidates with the highest $p_t(a)$ form the initial evaluation pool. For each candidate $a$, we tentatively execute $a$ and complete the remaining schedule using Most Work Remaining (MWKR) to obtain an estimated makespan $\widehat C_{\max}(a)$.
Let $\mathcal C_K(x_t)$ denote the final evaluation pool after applying the problem-specific candidate rules described below, and let $\widehat C_{\min}$ be the smallest estimated makespan in this pool. Among the candidates whose estimated makespans fall within a relative tolerance $\epsilon$ of $\widehat C_{\min}$, the environment executes the action with the highest $p_t(a)$:
\begin{equation}
\label{eq:a_t}
a_t=
\underset{\substack{a\in\mathcal C_K(x_t)\\
\widehat C_{\max}(a)\leq(1+\epsilon)\widehat C_{\min}}}
{\arg\max}\;p_t(a).
\end{equation}

The Top-K evaluation mechanism is applied across JSP, FJSP, and DFJSP with tailored configurations for their respective decision spaces. In DFJSP, because an initial factory assignment restricts all subsequent operations of the same job, a first-in, first-out (FIFO) candidate is additionally included within the fixed evaluation budget to enrich factory allocation diversity. When only one feasible action is available, the environment executes it directly without querying the model.

\subsection{Sys-1-Guided Search and Iterative Improvement}
\label{sec:4.3-sys-1-guided}

\begin{figure}
    \centering
    \includegraphics[trim=1pt 1pt 1pt 1pt, clip, width=\linewidth]{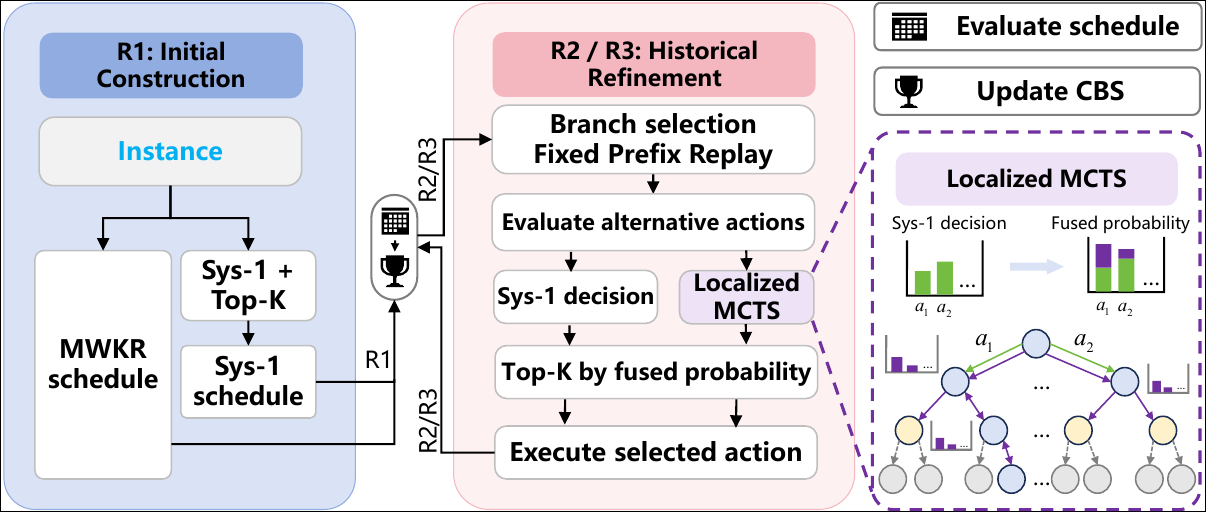}
    \caption{Overview of JevSched's FGIS.}
    \label{fig:loop}
    \par\vspace{-15pt}
\end{figure}

Sys-1 models compute action probabilities conditioned on the provided context and candidate set, which allows them to reassess alternatives when updated scheduling outcomes become available without modifying model parameters. Leveraging this property, JevSched introduces FGIS, which refines completed schedules by revisiting selected decisions and providing historical makespan and critical path information to the Sys-1 model, as shown in Fig.~\ref{fig:loop}.

FGIS initializes the current best solution (CBS) using a heuristic baseline, specifically Giffler-Thompson (GT) with MWKR for JSP, MWKR with earliest end time (EET) for FJSP, and MWKR with EET under whole-job factory commitment for DFJSP. In the first round, the pre-trained Sys-1 model directly constructs a complete schedule through sequential probabilistic decisions and updates the CBS. In subsequent iterations, FGIS randomly selects an eligible branching position from the reference schedule, replays all preceding decisions as a fixed prefix, and excludes the reference action from the replacement pool to encourage alternative exploration. Historical feedback provides the CBS makespan, the previous attempt’s makespan, their difference, and the critical-path action sequence of the CBS. At the selected branch, the feedback also identifies the excluded reference action.

In each refinement round, localized MCTS is applied at most once, at the selected branch state $x_b$. The first construction round and branches with a single eligible replacement bypass tree search. At the root, the Sys-1 probabilities are normalized over the eligible replacement actions and smoothed to form the prior $P(x_b,\cdot)$. Descendant nodes use uniform priors. Within each simulation, the tree policy selects an action at the current node $x$ according to the PUCT criterion:
\begin{equation}
    \label{eq:a_star}
    a_{\text{sim}}=\arg\max_{a\in\mathcal{C}(x)}
    \left[
    Q(x,a)+cP(x,a)
    \frac{\sqrt{1+N(x)}}{1+N(x,a)}
    \right],
\end{equation}
where $P(x,a)$ denotes the action prior at node x, and $Q(x,a)$ is the mean simulation return for edge $(x,a)$. The counts $N(x)$ and $N(x,a)$ record visits to the node and edge, respectively, and $c$ controls the exploration weight. Each simulation completes the remaining schedule using MWKR without further model queries. The completion return is backed up along the traversed path to update its edge values and visit counts.

After the simulations, we normalize the visit counts of the outgoing edges at the branch root $x_b$. For each eligible replacement action $a$, we combine its root visit fraction with its Sys-1 prior:
\begin{equation}
\label{eq:p_fuse}
\begin{split}
    p_{\mathrm{fuse}}(x_b,a) &= (1-\lambda)P(x_b,a) + \lambda \frac{N(x_b,a)}{\displaystyle\sum_{u\in\mathcal C(x_b)}N(x_b,u)}, \\
    a & \in\mathcal C(x_b).
\end{split}
\end{equation}
The fusion weight $\lambda\in[0,1]$ controls the contribution of the root visit distribution. At this branch, $p_{\mathrm{fuse}}$ determines both the Top-K ranking and the choice among candidates satisfying the completion tolerance in (\ref{eq:a_t}).
After the branch action is executed, the remaining schedule is constructed using the Sys-1 probabilities and the Top-K evaluation rule in (\ref{eq:a_t}). Each completed schedule is evaluated by makespan to update the CBS and provide fresh feedback for the next iteration. Throughout this process, model parameters remain fixed and tree search is restricted to selected branching points under a fixed simulation budget, avoiding extra model calls inside the search tree while keeping the Sys-1 model as the primary schedule constructor.

In refinement rounds, this feedback is inserted between the scheduling state and candidate choices of the decision prompt, as illustrated in Appendix~\ref{apd:prompts}.
\section{Experiments}

\begin{table*}[t]
    \centering
    \fontsize{6.5pt}{7pt}\selectfont
    \setlength{\tabcolsep}{0pt}
    \renewcommand{\arraystretch}{1.05}
    \newcommand{\tableunderline}[1]{%
      \begingroup
      \setbox0=\hbox{#1}
      \dimen0=\dp0\advance\dimen0 by 0.55pt%
      \copy0\kern-\wd0
      \smash{\raisebox{-\dimen0}{\rule{\wd0}{0.25pt}}}
      \endgroup
    }
    \caption{Comparative results on the Lawrence JSP benchmark instances.}
    \label{tab:jsp_la}
    \begin{tabular*}{\textwidth}{@{\extracolsep{\fill}} lccccccc@{}}
    \toprule
    {\textbf{Methods}} & {\textbf{10 $\times$ 5}} & {\textbf{10 $\times$ 10}} & {\textbf{15 $\times$ 5}} & {\textbf{15 $\times$ 10}} & {\textbf{20 $\times$ 5}} & {\textbf{20 $\times$ 10}} & {\textbf{Overall}} \\
    \midrule
    SPT & 713.00 (14.81\%) & 1000.20 (15.67\%) & 1054.00 (14.86\%) & 1263.60 (28.69\%) & 1343.40 (13.72\%) & 1648.00 (33.43\%) & 1170.37 (20.20\%) \\
    FIFO & 732.40 (17.95\%) & 1085.40 (25.32\%) & 1003.60 (9.57\%) & 1271.00 (29.40\%) & 1277.80 (7.97\%) & 1535.60 (24.46\%) & 1150.97 (19.11\%) \\
    MWKR & 865.00 (39.47\%) & 1260.00 (45.49\%) & 1206.20 (31.64\%) & 1537.20 (56.74\%) & 1414.40 (19.93\%) & 1867.60 (51.26\%) & 1358.40 (40.75\%) \\
    MOR & 720.00 (15.96\%) & 1022.40 (18.10\%) & 952.20 (3.93\%) & 1215.00 (23.67\%) & \underline{1227.80 (3.79\%)} & \underline{1491.20 (20.87\%)} & 1104.77 (14.39\%) \\
    GT-SPT & 811.20 (31.06\%) & 1157.60 (33.85\%) & 1043.40 (14.02\%) & 1365.00 (38.97\%) & 1297.60 (9.86\%) & 1679.20 (36.27\%) & 1225.67 (27.34\%) \\
    GT-MWKR & 749.20 (20.86\%) & 1060.60 (22.54\%) & 1024.20 (11.83\%) & 1224.80 (24.74\%) & 1286.00 (9.01\%) & 1542.00 (25.08\%) & 1147.80 (19.01\%) \\
    GT-MOR & 745.40 (19.93\%) & 1053.40 (21.50\%) & 991.40 (8.22\%) & 1234.60 (25.61\%) & 1246.20 (5.32\%) & 1560.40 (26.42\%) & 1138.57 (17.83\%) \\
    \midrule
    L2D & 740.80 (19.20\%) & 1078.80 (24.66\%) & 1082.40 (18.12\%) & 1297.80 (32.17\%) & 1291.40 (9.39\%) & 1722.40 (39.93\%) & 1202.27 (23.91\%) \\
    LLMCoSolver & \textbf{659.40 (6.22\%)} & \underline{969.40 (12.16\%)} & \textbf{928.20 (1.15\%)} & \textbf{1077.80 (9.63\%)} & 1231.00 (4.33\%) & 1543.60 (25.67\%) & \underline{1068.23 (9.86\%)} \\
    \midrule
    \textbf{JevSched} & \underline{668.40 (7.82\%)} & \textbf{960.00 (10.99\%)} & \underline{932.60 (1.70\%)} & \underline{1114.00 (13.30\%)} & \textbf{1206.60 (2.04\%)} & \textbf{1395.80 (13.16\%)} & \textbf{1046.23 (8.17\%)} \\
    \bottomrule
    \end{tabular*}
    
    \vspace{3pt}
    \parbox{\textwidth}{\tiny \textit{Note:} Results are reported as mean makespan (mean gap \%). Each size group contains five instances. Best and second-best results are \textbf{bolded} and \tableunderline{underlined}, respectively.}
\end{table*}

\begin{table*}[t]
   \centering
   \fontsize{6.5pt}{7pt}\selectfont
   \setlength{\tabcolsep}{0pt}
   \renewcommand{\arraystretch}{1.05}
   \newcommand{\tableunderline}[1]{%
     \begingroup
     \setbox0=\hbox{#1}%
     \dimen0=\dp0\advance\dimen0 by 0.55pt%
     \copy0\kern-\wd0%
     \smash{\raisebox{-\dimen0}{\rule{\wd0}{0.25pt}}}%
     \endgroup
   }

   \caption{Comparative results on the Brandimarte FJSP benchmark instances.}
   \label{tab:fjsp_mk}
   \begin{tabular*}{\textwidth}{@{\extracolsep{\fill}} l c c c c c c c c@{}}
   \toprule
   \textbf{Instances} & \textbf{Size} & \textbf{BKS} &
   \shortstack[c]{\textbf{SPT+}\textbf{EET}} &
   \shortstack[c]{\textbf{MOR+}\textbf{EET}} &
   \shortstack[c]{\textbf{FIFO+}\textbf{EET}} &
   \shortstack[c]{\textbf{MWKR+}\textbf{EET}} &
   \textbf{HGNN} &
   \textbf{JevSched} \\
   \midrule
   mk01 & $10 \times 6$ & 40 & 93 (132.50\%) & 48 (20.00\%) & 45 (12.50\%) & \tableunderline{44 (10.00\%)} & \textbf{43 (7.50\%)} & \textbf{43 (7.50\%)} \\
   mk02 & $10 \times 6$ & 26 & 73 (180.77\%) & 41 (57.69\%) & \tableunderline{32 (23.08\%)} & 33 (26.92\%) & 38 (46.15\%) & \textbf{29 (11.54\%)} \\
   mk03 & $15 \times 8$ & 204 & 514 (151.96\%) & 245 (20.10\%) & \textbf{204 (0.00\%)} & \textbf{204 (0.00\%)} & \tableunderline{208 (1.96\%)} & \textbf{204 (0.00\%)} \\
   mk04 & $15 \times 8$ & 60 & 114 (90.00\%) & 78 (30.00\%) & 77 (28.33\%) & 87 (45.00\%) & \tableunderline{71 (18.33\%)} & \textbf{68 (13.33\%)} \\
   mk05 & $15 \times 4$ & 172 & 401 (133.14\%) & 194 (12.79\%) & \tableunderline{185 (7.56\%)} & 191 (11.05\%) & 192 (11.63\%) & \textbf{178 (3.49\%)} \\
   mk06 & $10 \times 10$ & 57 & 127 (122.81\%) & 107 (87.72\%) & 73 (28.07\%) & \tableunderline{72 (26.32\%)} & 103 (80.70\%) & \textbf{71 (24.56\%)} \\
   mk07 & $20 \times 5$ & 139 & 274 (97.12\%) & 211 (51.80\%) & \tableunderline{165 (18.71\%)} & 174 (25.18\%) & 215 (54.68\%) & \textbf{144 (3.60\%)} \\
   mk08 & $20 \times 10$ & 523 & 1627 (211.09\%) & 551 (5.35\%) & \tableunderline{531 (1.53\%)} & 566 (8.22\%) & \textbf{523 (0.00\%)} & \textbf{523 (0.00\%)} \\
   mk09 & $20 \times 10$ & 307 & 1319 (329.64\%) & 382 (24.43\%) & 341 (11.07\%) & 375 (22.15\%) & \tableunderline{333 (8.47\%)} & \textbf{323 (5.21\%)} \\
   mk10 & $20 \times 15$ & 189 & 923 (388.36\%) & 281 (48.68\%) & 247 (30.69\%) & \tableunderline{233 (23.28\%)} & 266 (40.74\%) & \textbf{222 (17.46\%)} \\
   \midrule
   Overall &  &  & 546.50 (183.74\%) & 213.80 (35.86\%) & \tableunderline{190.00 (16.15\%)} & 197.90 (19.81\%) & 199.20 (27.02\%) & \textbf{180.50 (8.67\%)} \\
   \bottomrule
   \end{tabular*}
\end{table*}

\begin{table*}[t]
    \centering
    \fontsize{6.5pt}{7pt}\selectfont
    \setlength{\tabcolsep}{0pt}
    \renewcommand{\arraystretch}{1.05}

    \newcommand{\tableunderline}[1]{%
      \begingroup
      \setbox0=\hbox{#1}%
      \dimen0=\dp0\advance\dimen0 by 0.55pt%
      \copy0\kern-\wd0%
      \smash{\raisebox{-\dimen0}{\rule{\wd0}{0.25pt}}}%
      \endgroup
    }

    \caption{Comparative results on the Brandimarte DFJSP benchmark instances.}
    \label{tab:dfjsp_mk}

    \begin{tabular*}{\textwidth}{@{\extracolsep{\fill}} l c c c c c c c c c@{}}
    \toprule
    \textbf{Instances} & \textbf{Size} & \textbf{BKS} &
    \shortstack[c]{\textbf{SPT+}\textbf{EET}} &
    \shortstack[c]{\textbf{FIFO+}\textbf{EET}} &
    \shortstack[c]{\textbf{MWKR+}\textbf{EET}} &
    \shortstack[c]{\textbf{MOR+}\textbf{EET}} &
    \shortstack[c]{\textbf{LB-FA+MWKR+}\textbf{EET}} &
    \shortstack[c]{\textbf{Greedy-}\textbf{EF}} &
    \textbf{JevSched} \\
    \midrule

    mk01 & $2 \times 10 \times 6$ & 24 &
    64 (166.67\%) & 34 (41.67\%) &
    \tableunderline{27 (12.50\%)} & 39 (62.50\%) &
    41 (70.83\%) & 33 (37.50\%) &
    \textbf{26 (8.33\%)} \\

    mk02 & $2 \times 10 \times 6$ & 19 &
    45 (136.84\%) & 23 (21.05\%) &
    \tableunderline{21 (10.53\%)} & 25 (31.58\%) &
    22 (15.79\%) & 31 (63.16\%) &
    \textbf{20 (5.26\%)} \\

    mk03 & $2 \times 15 \times 8$ & 103 &
    293 (184.47\%) & 136 (32.04\%) &
    \tableunderline{115 (11.65\%)} & 146 (41.75\%) &
    127 (23.30\%) & 180 (74.76\%) &
    \textbf{105 (1.94\%)} \\

    mk04 & $2 \times 15 \times 8$ & 39 &
    64 (64.10\%) & 51 (30.77\%) &
    \tableunderline{50 (28.21\%)} & 60 (53.85\%) &
    \tableunderline{50 (28.21\%)} & 55 (41.03\%) &
    \textbf{45 (15.38\%)} \\

    mk05 & $2 \times 15 \times 4$ & 87 &
    238 (173.56\%) & 118 (35.63\%) &
    118 (35.63\%) & 118 (35.63\%) &
    \tableunderline{110 (26.44\%)} & 136 (56.32\%) &
    \textbf{102 (17.24\%)} \\

    mk06 & $2 \times 10 \times 10$ & 43 &
    88 (104.65\%) & 59 (37.21\%) &
    59 (37.21\%) & 59 (37.21\%) &
    \tableunderline{51 (18.60\%)} &
    54 (25.58\%) &
    \textbf{49 (13.95\%)} \\

    mk07 & $2 \times 20 \times 5$ & 71 &
    166 (133.80\%) & 101 (42.25\%) &
    \tableunderline{93 (30.99\%)} & 101 (42.25\%) &
    109 (53.52\%) & 127 (78.87\%) &
    \textbf{82 (15.49\%)} \\

    mk08 & $2 \times 20 \times 10$ & 262 &
    866 (230.53\%) & 348 (32.82\%) &
    338 (29.01\%) & 350 (33.59\%) &
    \tableunderline{332 (26.72\%)} & 368 (40.46\%) &
    \textbf{281 (7.25\%)} \\

    mk09 & $2 \times 20 \times 10$ & 170 &
    661 (288.82\%) & 263 (54.71\%) &
    247 (45.29\%) & 245 (44.12\%) &
    \tableunderline{238 (40.00\%)} &
    294 (72.94\%) &
    \textbf{208 (22.35\%)} \\

    mk10 & $2 \times 20 \times 15$ & 125 &
    505 (304.00\%) & 165 (32.00\%) &
    170 (36.00\%) & 184 (47.20\%) &
    \tableunderline{162 (29.60\%)} & 229 (83.20\%) &
    \textbf{152 (21.60\%)} \\

    \midrule

    Overall &  &  &
    299.00 (178.75\%) &
    129.80 (36.02\%) &
    \tableunderline{123.80 (27.70\%)} &
    132.70 (42.97\%) &
    124.20 (33.30\%) &
    150.70 (57.38\%) &
    \textbf{107.00 (12.88\%)} \\

    \bottomrule
    \end{tabular*}
\end{table*}

We evaluate JevSched across three scheduling problems, JSP, FJSP, and DFJSP, to assess whether probability-guided scheduling with a pre-trained Sys-1 model, Jev-1.13.0, can match or surpass methods that rely on task-specific training or manual design. We opt for Jev given its current standing as the most representative Sys-1 model. Comparative results on standard benchmarks examine overall solution quality against conventional dispatching rules, learning-based methods, and LLM-based solvers in Section~\ref{sec:5.2-comparative}. Ablation studies then isolate the contributions of Sys-1 decision guidance, prompt design, and each search component in Section~\ref{sec:5.3-ablation}. Finally, an evaluation across eight Sys-1 models and four generative LLMs on JSP assesses the framework's compatibility with different model backbones and its practical tradeoffs in inference cost and completion reliability in Section~\ref{sec:5.4-discussion}.

\subsection{Experimental Setup}

\textbf{Benchmark Instances.}
We evaluate JevSched on three shop scheduling problems: JSP, FJSP, and DFJSP. For JSP, we use 30 Lawrence instances (la01-la30) of varying sizes. FJSP experiments employ ten Brandimarte instances (mk01-mk10) to evaluate joint operation sequencing and machine assignment. For DFJSP, we adopt their two-factory extensions, where each factory has an identical machine set, and all operations of a job must be processed within the same factory.

\textbf{Comparison Methods.}
We compare JevSched with conventional dispatching rules, model-free search variants, learning-based methods, and LLM-based solvers. The baselines include Shortest Processing Time (SPT), MWKR, Most Operations Remaining (MOR), Load Balanced Factory Assignment (LB-FA), and Greedy-Earliest Finish (Greedy-EF). We use HGNN \cite{song2022flexible} and L2D \cite{zhang2020learning} as our learning-based baselines, and LLMCoSolver \cite{jiang2026large} as the LLM-based baseline, which is trained with massive datasets. We also evaluate direct Sys-1 schedule construction without search to test the basic scheduling capabilities of the model. The main experiments and ablation studies use Jev-1.13.0 without task-specific fine-tuning. In total, we evaluate eight Sys-1 models, including Jev-1.13.0, and four generative LLMs. These models cover both online API access and local deployment, with their detailed results reported in Table~\ref{tab:model_comparison}.

\textbf{Computational Environment.}
We conduct local model inference on a machine equipped with an Intel(R) Xeon(R) Gold 6330 CPU @ 2.00GHz and four NVIDIA GeForce RTX 4090 GPUs. For fair comparison, each locally evaluated model is restricted to a single GPU.

\textbf{Evaluation Protocol.}
Solution quality is assessed using makespan $C_{\max}$ and the relative gap to the best-known solution (BKS):
\begin{equation}
    \label{eq:gap}
    \mathrm{Gap}(\%) =
    \frac{C_{\max}-C_{\mathrm{BKS}}}
    {C_{\mathrm{BKS}}}\times 100,
\end{equation}
where $C_{\mathrm{BKS}}$ denotes the best-known makespan \cite{jsplib2014,fjsplib, anh2026solving}. We report average gaps and win/tie/loss (i.e., W/T/L, against JevSched) statistics, alongside model calls and inference cost. All reported schedules are complete and feasible. For model comparisons involving failed instances, mean makespan and gap are computed over successfully solved instances only, with the number of failures reported separately.

\subsection{Comparative Results}
\label{sec:5.2-comparative}

We evaluate JevSched on 30 Lawrence JSP benchmark instances against conventional dispatching rules, reinforcement learning, and the LLM-based methods. As shown in Table~\ref{tab:jsp_la}, JevSched achieves the lowest average makespan of 1046.23 and an average gap of 8.17\% among all compared methods. Compared with MOR, the strongest conventional dispatching rule, JevSched reduces the average gap from 14.39\% to 8.17\%, achieving an improvement of 6.22 percentage points. It also outperforms LLMCoSolver (9.86\%), the strongest competing solver overall, by 1.69 percentage points without any task-specific fine-tuning.

Extending the evaluation to FJSP, we compare JevSched with conventional dispatching rules combined with EET machine assignment and the learning-based method HGNN on ten Brandimarte instances. As shown in Table~\ref{tab:fjsp_mk}, JevSched achieves a mean makespan of 180.50 and an average gap of 8.67\%, compared with 16.15\% for FIFO+EET and 27.02\% for HGNN. JevSched outperforms HGNN on eight instances and ties on the remaining two, achieving the best or jointly best makespan among the compared methods on all ten instances.

Finally, we evaluate JevSched on ten two-factory Brandimarte DFJSP instances, where each job must be assigned to a single factory in addition to operation sequencing and machine selection. As shown in Table~\ref{tab:dfjsp_mk}, JevSched achieves the lowest average makespan of 107.00 and an average gap of 12.88\%, outperforming all six conventional heuristics across every instance. Compared with MWKR+EET, the strongest baseline in terms of average gap (27.70\%), JevSched reduces the gap by 14.82 percentage points. These results support the applicability of the same decision framework to scheduling problems involving factory allocation.

\begin{figure}
    \centering
    \includegraphics[width=\linewidth]{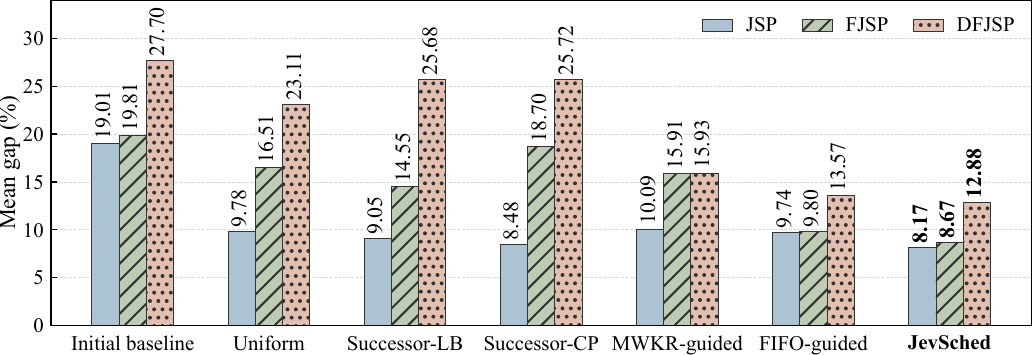}
    \vspace{-15pt}
    \caption{Ablation results of Jev decision guidance across JSP, FJSP, and DFJSP benchmarks.}
    \label{fig:ablation-all}
    \par\vspace{-15pt}
\end{figure}

\subsection{Ablation Study}
\label{sec:5.3-ablation}

\textbf{Effect of Sys-1 Decision Guidance.} To evaluate the contribution of Sys-1 decision guidance, we replace model-derived action preferences with heuristic and uniform alternatives while keeping the environments, feasibility constraints, and search procedures unchanged. As shown in Fig.~\ref{fig:ablation-all}, JevSched achieves the lowest average gap across JSP (8.17\%), FJSP (8.67\%), and DFJSP (12.88\%), improving over the strongest alternative on each problem by 0.31, 1.13, and 0.69 percentage points, respectively. Although individual instances exhibit mixed outcomes, pre-trained Sys-1 preferences provide stronger aggregate guidance than rule-based or uniform priors across all three scheduling benchmarks.

\textbf{Effect of Prompt Design.} To investigate how state representation affects decision quality, we compare four prompt configurations on the FJSP benchmarks. As shown in Table~\ref{tab:ablation_prompt}, the full prompt (P0, 8.67\%) achieves the best overall performance. Removing explicit remaining route information (P1) causes a modest drop to 9.94\%, whereas removing graph-derived state (P2) leads to a much sharper degradation to 12.73\% and worsens eight of the ten instances. Retaining only basic current-state descriptions (P3) further degrades performance to 16.81\%. These results highlight the importance of graph-derived state indicators, while explicit remaining routes provide additional scheduling context.

\textbf{Effect of Search Mechanisms.} To examine search components and candidate set construction, we evaluate eight ablation variants against the full framework (S0) on the JSP benchmarks, as reported in Table~\ref{tab:ablation_mechanism}. Jointly removing Top-K and MCTS (S4) further degrades performance, and removing iterative search altogether in single-pass execution (S5) yields a substantially larger gap. Under this evaluation, these patterns suggest that Top-K (S1) evaluation serves as the primary driver of average makespan reduction, while removing MCTS (S2) or historical feedback (S3) produces smaller changes in average performance.

Variants S5 through S8 further highlight an interaction between GT candidate filtering and prompt richness. Under GT filtering, the full prompt (S5) substantially outperforms the basic prompt (S7). Without GT filtering, performance degrades sharply under both prompts, and the full prompt (S6) is worse than the basic prompt (S8), indicating that richer state information does not consistently improve decisions when the candidate set is unrestricted. These results highlight the importance of candidate filtering and its interaction with prompt design.

\begin{table}[t]
    \centering
    \fontsize{7.5pt}{8.0pt}\selectfont
    \setlength{\tabcolsep}{0pt}
    \renewcommand{\arraystretch}{1.15}
    \caption{Effect of prompt design on FJSP (mk01-mk10).}
    \label{tab:ablation_prompt}
    \begin{tabular*}{\columnwidth}{@{\extracolsep{\fill}} l c c c @{}}
    \toprule
    \textbf{Variant} & \textbf{Mean $C_{\max}$} & \textbf{Gap (\%)} & \textbf{W/T/L} \\
    \midrule
    \textbf{P0: JevSched (full prompt)} & \textbf{180.50} & \textbf{8.67} & -- \\
    P1: w/o explicit remaining routes & 181.40 & 9.94 & 2 / 5 / 3 \\
    P2: w/o current-state derived indicators & 185.80 & 12.73 & 0 / 2 / 8 \\
    P3: Basic current-state prompt & 191.50 & 16.81 & 0 / 1 / 9 \\
    \bottomrule
    \end{tabular*}\par
\end{table}

\begin{table}[t]
    \centering
    \fontsize{7.5pt}{8.0pt}\selectfont
    \setlength{\tabcolsep}{0pt}
    \renewcommand{\arraystretch}{1.15}
    \caption{Effect of search mechanisms on JSP (la01-la30).}
    \label{tab:ablation_mechanism}
    \begin{tabular*}{\columnwidth}{@{\extracolsep{\fill}} l c c c @{}}
    \toprule
    \textbf{Variant} & \textbf{Mean $C_{\max}$} & \textbf{Gap (\%)} & \textbf{W/T/L} \\
    \midrule
    \textbf{S0: JevSched (full search)} & \textbf{1046.23} & \textbf{8.17} & -- \\
    S1: w/o Top-K & 1051.73 & 8.77 & 12 / 6 / 12 \\
    S2: w/o MCTS & 1047.37 & 8.22 & 4 / 18 / 8 \\
    S3: w/o historical feedback & 1047.93 & 8.28 & 6 / 15 / 9 \\
    S4: w/o Top-K and MCTS & 1054.77 & 9.24 & 11 / 5 / 14 \\
    S5: Jev-only (single pass) & 1081.83 & 11.99 & 7 / 3 / 20 \\
    S6: S5 w/o GT filtering & 2106.37 & 106.88 & 0 / 0 / 30 \\
    S7: S5 with basic prompt (P3) & 1240.97 & 27.47 & 0 / 0 / 30 \\
    S8: S6 with basic prompt (P3) & 1285.53 & 32.86 & 0 / 0 / 30 \\
    \bottomrule
    \end{tabular*}\par
\end{table}

\begin{table}[t]
    \centering
    \fontsize{7.5pt}{8.0pt}\selectfont
    \setlength{\tabcolsep}{2pt}
    \renewcommand{\arraystretch}{1.12}

    \caption{Model comparison on JSP Lawrence instances la01-la30.}
    \label{tab:model_comparison}

    \begin{tabular*}{\columnwidth}{@{\extracolsep{\fill}} lrrrrr@{}}
    \toprule
    \begin{tabular}[c]{@{}l@{}}\textbf{Model}\end{tabular}
        & \multicolumn{1}{c}{\begin{tabular}[c]{@{}c@{}}\textbf{Mean}\\\textbf{$C_{\max}$}\end{tabular}}
        & \multicolumn{1}{c}{\begin{tabular}[c]{@{}c@{}}\textbf{Gap}\\\textbf{(\%)}\end{tabular}}
        & \multicolumn{1}{c}{\begin{tabular}[c]{@{}c@{}}\textbf{Calls}\end{tabular}}
        & \multicolumn{1}{c}{\begin{tabular}[c]{@{}c@{}}\textbf{Cost\textsuperscript{*}}\\\textbf{(USD)}\end{tabular}}
        & \multicolumn{1}{c}{\begin{tabular}[c]{@{}c@{}}\textbf{Inst.}\\\textbf{Fails}\end{tabular}} \\
    \midrule
    \multicolumn{6}{@{}l}{\textbf{\textit{\scriptsize Proposed configuration}}} \\
    Jev-1.13.0
        & 1046.23 & 8.17 & 5587 & 0.424 & 0 \\
    \midrule
    \multicolumn{6}{@{}l}{\textbf{\textit{\scriptsize Model-free controls}}} \\
    Uniform & 1064.10 & 9.78 & N/A & N/A & N/A \\
    Successor-CP & 1050.13 & 8.48 & N/A & N/A & N/A \\
    \midrule
    \multicolumn{6}{@{}l}{\textbf{\textit{\scriptsize Online Sys-1 models API}}} \\
    Microsoft-Decision-1
        & \underline{1037.40} & \textbf{7.11} & 5606 & 0.441 & 0 \\
    Perplexity-Decider-v1.3
        & 1039.77 & 7.51 & 5554 & 0\rlap{\textsuperscript{**}} & 0 \\
    Drex-v2.0
        & 1039.60 & 7.62 & 5584 & 0.511 & 0 \\
    Liquid-D1-Ultra
        & 1049.30 & 8.53 & 5453 & 0.314 & 0 \\
    \midrule
    \multicolumn{6}{@{}l}{\textbf{\textit{\scriptsize Online LLMs API}}} \\
    DeepSeek-V4.1-Flash-1017
        & \textbf{1035.20} & \underline{7.14} & 5694 & 1.586 & 0 \\
    DeepSeek-V4.1-Flash-1017 (S8)
        & 1324.10 & 36.06 & 3296 & 0.429 & 0 \\
    Qwen3.8-flash
        & 1040.63\textsuperscript{\dag} & 7.83\textsuperscript{\dag} & 5334 & 1.028 & 3 \\
    Qwen3.8-flash (S8)
        & 1274.47 & 30.94 & 3322 & 0.389 & 0 \\
    \midrule
    \multicolumn{6}{@{}l}{\textbf{\textit{\scriptsize Local Sys-1 models deployment}}} \\
    Elephant-1-9B
        & 1042.13 & 7.75 & 5527 & 0 & 0 \\
    H2O-Lightning-4B
        & 1055.73 & 8.85 & 5471 & 0 & 0 \\
    Laya-0.4B
        & 1081.70 & 11.66 & 5398 & 0 & 0 \\
    \midrule
    \multicolumn{6}{@{}l}{\textbf{\textit{\scriptsize Local LLMs deployment}}} \\
    Llama-3.1-8B-Instruct
        & 838.50\textsuperscript{\dag} & 7.33\textsuperscript{\dag} & 1817 & 0 & 24 \\
    Llama-3.1-8B-Instruct (S8)
        & 1589.09\textsuperscript{\dag} & 75.42\textsuperscript{\dag} & 2968 & 0 & 8 \\
    Qwen-3.5-9B
        & 1055.65\textsuperscript{\dag} & 9.38\textsuperscript{\dag} & 4480 & 0 & 13 \\
    Qwen-3.5-9B (S8)
        & 1391.60 & 42.37 & 3314 & 0 & 0 \\
    
    \bottomrule
    \end{tabular*}

    \vspace{2pt}
    \parbox{\linewidth}{\tiny

    \textsuperscript{*} Cost includes only API inference, excluding local deployment expenses (e.g., electricity).
        
    \textsuperscript{**} The Perplexity-Decider-v1.3 endpoint on OpenRouter was free during experiments.
        
    \textsuperscript{\dag} Mean $C_{\max}$ and gap cover successful instances only. Error instances failed despite two consecutive attempts.
    }
    \par\vspace{-35pt}
\end{table}

\subsection{Discussion}
\label{sec:5.4-discussion}
Table~\ref{tab:model_comparison} shows that all eight Sys-1 models successfully solve the 30 JSP instances, demonstrating JevSched's compatibility with different decision backbones. Among online Sys-1 models, Microsoft-Decision-1 achieves the lowest average gap of 7.11\%, comparable to DeepSeek-V4.1-Flash-1017 (7.14\%), while incurring a lower API cost (\$0.441 versus \$1.586). Among local models, Elephant-1-9B achieves a gap of 7.75\% without external API charges, although local computational costs are excluded.

Unlike Sys-1 models that directly provide action probabilities, generative LLMs return ranked action identifiers, as detailed in Appendix~\ref{apd:implementation-details}.  Compared with generative LLMs, Sys-1 models achieve comparable scheduling quality with substantially lower API costs and higher overall completion rates under the full configuration. All eight Sys-1 models successfully complete 240 of 240 JSP runs, whereas the four generative LLMs complete 80 of 120 runs. Although the simplified S8 configuration increases the LLM completion count to 112 of 120, scheduling quality generally declines. These results suggest that direct probabilistic decision-making offers a favorable balance of solution quality, inference cost, and execution reliability. Detailed results and failure types are provided in Appendix~\ref{apd:detailed}.

\section{Conclusion}
This paper presents JevSched, the first unified framework for applying pre-trained Sys-1 models to JSP, FJSP, and DFJSP without task-specific training. Experimental results demonstrate competitive scheduling performance across all three heterogeneous problems, while evaluations with eight Sys-1 models on JSP indicate that the framework can accommodate different decision backbones. The ablation results further support the value of structured scheduling information and probability-guided candidate evaluation. In future work, we plan to construct structured scheduling decision datasets from high-quality trajectories to support lightweight domain adaptation and preference fine-tuning, compact locally deployed models, and to extend the framework toward larger-scale instances and multi-objective scheduling settings.

\section*{Impact Statement}
This work explores pre-trained Sys-1 models for shop scheduling, with potential benefits for production planning and resource allocation. Practical deployment requires reliable and transparent decisions, human oversight, and consideration of worker well-being. Further validation in real manufacturing environments is needed.

\bibliographystyle{icml2027}
\bibliography{references}

\clearpage
\appendix
\onecolumn
\appendix
\section{Prompts of JevSched}
\label{apd:prompts}

\begin{figure*}[!b]
    \centering
    \includegraphics[width=\linewidth]{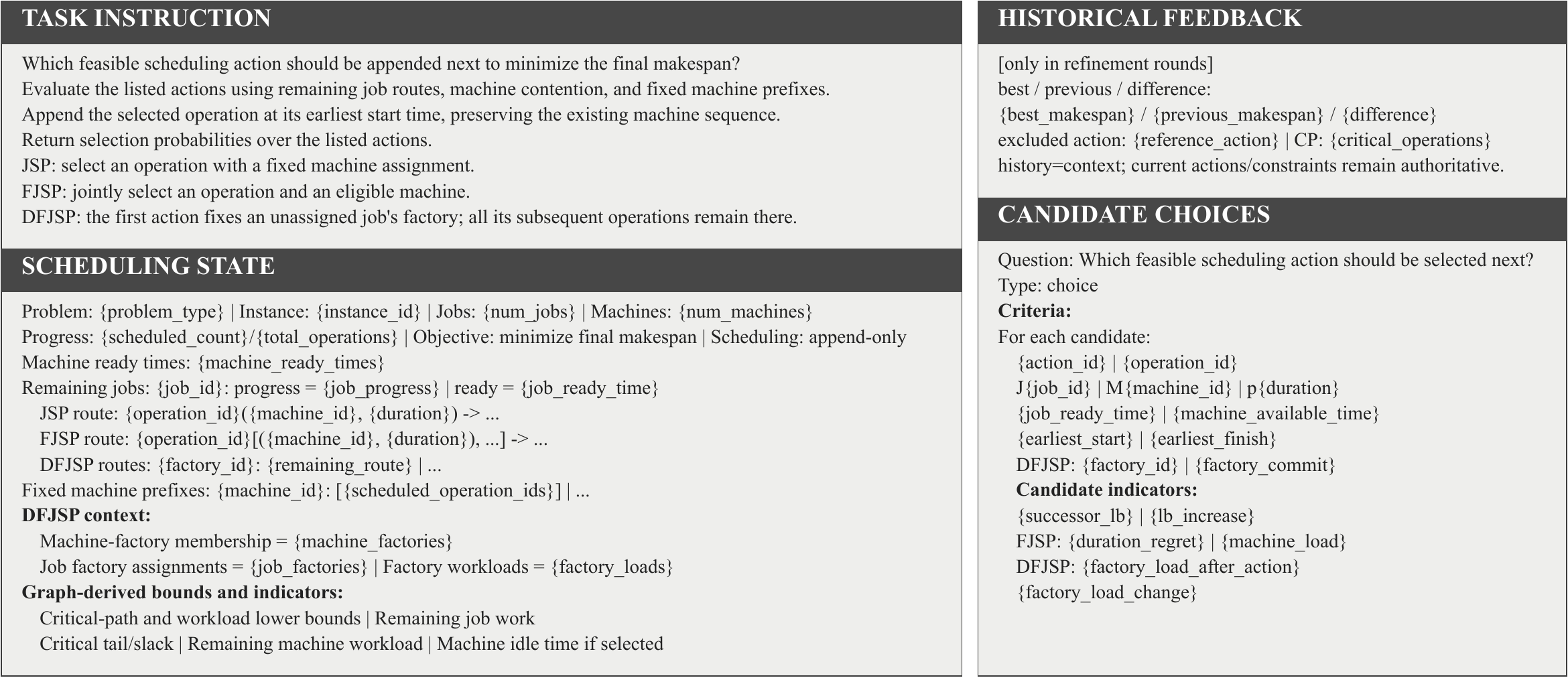}
    \vspace{-15pt}
    \caption{An illustration of the decision prompt template used in JevSched.}
    \label{fig:decision_prompt}
\end{figure*}

Fig.~\ref{fig:decision_prompt} illustrates the decision prompt template used in JevSched. It comprises three components: the task instruction, scheduling state, and candidate choices. The task instruction specifies the objective of minimizing the final makespan and directs the model to evaluate feasible scheduling actions. The scheduling state is constructed through the graph-to-text transformation described in Section~\ref{sec:4.1-scheduling-state}, incorporating scheduling progress, machine availability, remaining job operations, and established machine sequences. Additional graph-derived bounds and indicators can be included to describe remaining processing requirements and potential resource conflicts.

In refinement rounds, when feedback is enabled, an additional historical-feedback block is inserted between the scheduling state and candidate choices. This block is omitted in the initial round and records the best and previous complete makespans, their difference, the reference action excluded from the current candidate set when applicable, and critical-path information from the CBS schedule. The feedback provides contextual evidence only; the current feasible candidates and scheduling constraints remain authoritative.

The candidate choices describe feasible actions at the current decision step, including the associated operation, job, machine, processing time, resource readiness, and earliest feasible start and completion times. For JSP, candidates correspond to operation selections with predetermined machine assignments, whereas FJSP considers operation-machine pairs with alternative processing options. For DFJSP, selecting the first operation-machine pair of an unassigned job also determines its factory, to which all subsequent operations of that job are restricted. Problem-specific attributes are incorporated when applicable, while the overall prompt structure remains consistent. The scheduling environment ensures that the listed candidates are feasible, allowing Sys-1 models to assign selection probabilities without enforcing scheduling constraints or generating complete schedules. The placeholders in Fig.~\ref{fig:decision_prompt}, including those in the optional historical-feedback block, represent information dynamically populated according to the scheduling instance and current decision state.

\section{Graph construction for JSP, FJSP, and DFJSP}

\begin{figure*}
    \centering
    \includegraphics[trim=2pt 2pt 2pt 2pt, clip, width=\linewidth]{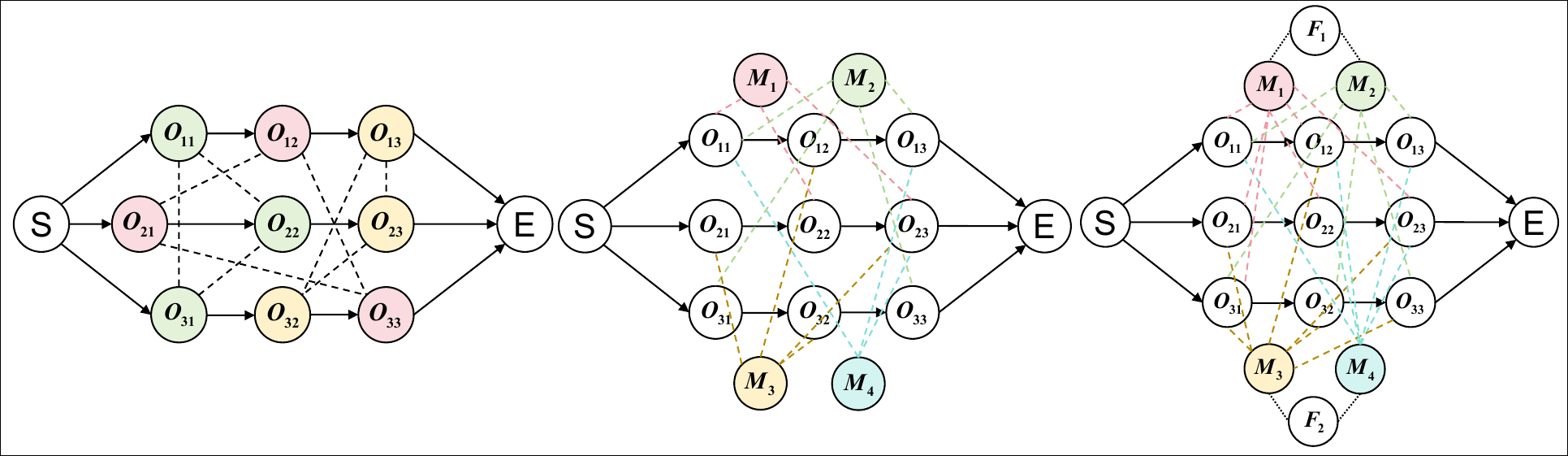}
    \vspace{-15pt}
    \caption{Graph scheduling representations for JSP, FJSP, and DFJSP. Machine and factory symbols illustrate resource relations, while the core scheduling graph uses operation nodes.}
    \label{fig:graph}
\end{figure*}

Fig.~\ref{fig:graph} illustrates the scheduling graphs and resource relations for JSP, FJSP, and DFJSP. Nodes $S$ and $E$ are the virtual operation nodes representing the beginning and the end of the schedule, whose processing time is zero. Job precedence edges remain fixed, while directed machine-order edges record processing sequences established during scheduling. (i) For \textbf{JSP}, each operation has a fixed machine assignment. Scheduling an operation appends it to the corresponding machine sequence, establishing additional ordering constraints. (ii) For \textbf{FJSP}, relations between operations and machines represent eligible processing alternatives and their durations. The actual machine-order edges are determined as assignments are made. (iii) And for \textbf{DFJSP}, machine-factory relations describe factory membership. Assigning the first operation of a job determines its factory, restricting subsequent machine choices to that factory.

\begin{algorithm}[t]
\caption{JevSched decision-making process}
\label{alg:jevsched}
\scriptsize
\renewcommand{\algorithmicrequire}{\textbf{Input:}}
\renewcommand{\algorithmicensure}{\textbf{Output:}}
\begin{algorithmic}[1]
\Require Instance $\mathcal{I}$, Sys-1 model $\pi_\theta$, rounds $R$, Top-K parameters $(K,\epsilon)$, MCTS configuration $\mathcal{M}$, fusion weight $\lambda$
\Ensure Best complete schedule $S^\star$
\State $S^\star\gets\mathrm{HeuristicSchedule}(\mathcal{I})$; history $H\gets\varnothing$
\For{$r=1,\ldots,R$}
    \State Initialize empty state $x$, feedback $h\gets\varnothing$, and branch $t_b\gets\bot$
    \If{$r>1$}
        \State Randomly select an eligible decision position $t_b$ in $S^\star$
        \State Restore $x$ by replaying the decisions preceding $t_b$
        \State $h\gets\mathrm{BuildFeedback}(S^\star,H,t_b)$
    \EndIf
    \While{$x$ is not terminal}
        \State Obtain $C(x)$; at $t_b$, exclude the reference action from the replacement pool
        \If{$|\mathcal{C}(x)| = 1$}
            \State $a_t \gets$ the sole action in $\mathcal{C}(x)$
        \Else
            \State Construct the prompt using $d(x)$, $\mathcal{C}(x)$, and $h$
            \State Obtain the Sys-1 probabilities $p$ using (4)
            \State $p_t \gets p$
            \If{$x$ is the selected branch root}
                \State Normalize and smooth $p$ over $\mathcal{C}(x)$ to obtain $P$
                \State $N_{\mathrm{root}} \gets
                    \mathrm{LocalizedMCTS}(x,\mathcal{C}(x),P,\mathcal{M})$ using (\ref{eq:a_star})
                \State $p_t \gets \mathrm{Fuse}(P,N_{\mathrm{root}},\lambda)$ using (\ref{eq:p_fuse})
            \EndIf
        \State $a_t \gets
            \mathrm{TopKCorrection}(x,\mathcal{C}(x),p_t,K,\epsilon)$ using (\ref{eq:a_t})
    \EndIf
    \State Execute $a_t$ and update $x$
        
    \EndWhile
    \State Extract the complete schedule $S$ from $x$ and record it in $H$
    \State \textbf{if} $C_{\max}(S)<C_{\max}(S^\star)$ \textbf{then} $S^\star\gets S$
\EndFor
\State \textbf{return} $S^\star$
\end{algorithmic}
\end{algorithm}

Across the three problems, the environment derives feasible actions and scheduling features from the evolving representation. Critical-path analysis uses job-precedence edges and resolved machine-order edges, while machine alternatives and factory membership determine resource eligibility. The resulting job progress, remaining routes, resource availability, and graph-derived indicators are organized into the textual scheduling state described in Section~\ref{sec:4.1-scheduling-state}.

\section{JevSched Algorithms}

Algorithm~\ref{alg:jevsched} summarizes the iterative scheduling procedure. \textsc{HeuristicSchedule} initializes the CBS, while $H$ stores completed scheduling attempts. At selected branches, \textsc{LocalizedMCTS} returns the root action visit counts. Equation (\ref{eq:p_fuse}) combines their normalized distribution with the root prior, and \textsc{TOPKCORRECTION} uses the fused probabilities for both candidate ranking and the final selection in (\ref{eq:a_t}). These completions are used only for candidate evaluation. The selected action is executed in the actual scheduling environment.

\section{Implementation Details and Hyperparameters}
\label{apd:implementation-details}

\begin{figure*}
    \centering
    \includegraphics[width=\linewidth]{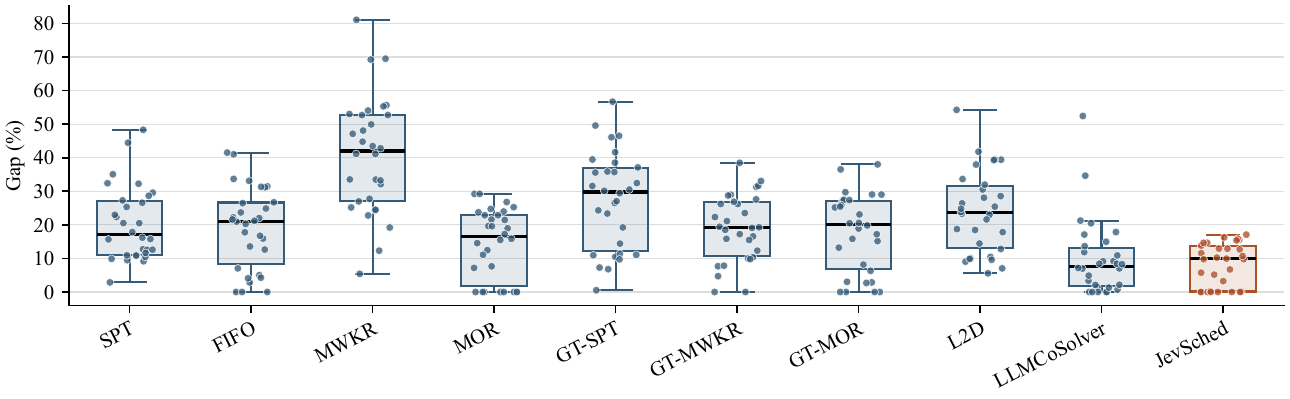}
    \vspace{-25pt}
    \caption{Distribution of makespan gaps across the 30 Lawrence JSP instances.}
    \label{fig:detailed_jsp}
    \par\vspace{-10pt}
\end{figure*}

JevSched is implemented in Python with separate scheduling environments for JSP, FJSP, and DFJSP. The main experiments use Jev-1.13.0 with fixed model parameters and include critical-path information and action-conditioned successor features in the prompt. Table~\ref{tab:settings} summarizes the algorithm hyperparameters, heuristic policies, and candidate construction rules used in the main experiments.

For online evaluations, Jev-1.13.0 is accessed directly through the TypeSafe API. Microsoft-Decision-1, Perplexity-Decider-v1.3, Drex-v2.0, and Liquid-D1-Ultra are accessed through the OpenRouter Decisions API, with Azure, Perplexity, DeepInfra, and Liquid as their respective providers. The generative LLMs, DeepSeek-V4.1-Flash-1017 and Qwen3.8-flash, are accessed through the DeepSeek API and Alibaba Cloud Model Studio, respectively. Both models operate with thinking disabled, and DeepSeek uses the API identifier deepseek-flash. The inference hardware and numerical precision of online services are managed by their providers and are not publicly specified.

For local deployments, Elephant-1-9B uses the OneJev decision engine with a BF16 backbone and an FP32 decision head. H2O-Lightning-4B is deployed through Hugging Face Transformers with BF16 inference and FP32 logits, while Laya-0.4B employs its custom serving framework with AMP BF16. The local generative LLMs, Llama-3.1-8B-Instruct and Qwen-3.5-9B, use Transformers with BF16 GPU inference and FP32 CPU fallback. Qwen-3.5-9B additionally maintains FP32 precision for its Mamba submodules. The implementations use Python 3.11.11, with model-specific dependencies including PyTorch 2.11 development builds, Transformers 4.50.3, 5.19.0, and 5.20.2, and the corresponding model-specific inference frameworks.

Under the full configuration, generative LLMs directly output an ordered list of up to $K=3$ feasible actions instead of selection probabilities. To maintain compatibility with the search framework, we convert the rankings into normalized reciprocal-rank weights, assigning zero weight to unranked actions. Under the S8 configuration described in Table~\ref{tab:ablation_mechanism}, generative LLMs make independent decisions using simplified prompts without conversation history or search enhancements.

\begin{table*}[t]
    \centering
    \fontsize{7.5pt}{8.5pt}\selectfont
    \renewcommand{\arraystretch}{1.12}
    \caption{Implementation settings and hyperparameters of JevSched in the main experiments.}
    \label{tab:settings}
    \begin{tabular*}{\textwidth}{@{} ll @{\extracolsep{\fill}} ll @{}}
    \toprule
    \textbf{Setting} & \textbf{Value} & \textbf{Setting} & \textbf{Value} \\
    \midrule
    Sys-1 model & Jev-1.13.0 & MCTS simulations per branching decision & 8 \\
    Random seed & 42 & Maximum MCTS depth & 3 \\
    Construction rounds (including the first) & 3 & PUCT coefficient $c$ & 1.0 \\
    Historical feedback & Enabled & Prior smoothing & 0.05 \\
    Branch-position selection & Random & Internal-node prior & Uniform \\
    Critical-path and successor features & Enabled & MCTS rollout policy & MWKR \\
    Candidate construction & JSP: GT; FJSP/DFJSP: filtered ready actions & Root visit fusion weight $\lambda$ & 0.5 \\
    Top-K size $K$ & 3 & Model queries inside MCTS simulations & 0 \\
    Completion tolerance $\epsilon$ & 0.01 & Suffix completion policy & MWKR \\
    \bottomrule
    \end{tabular*}\par
    \vspace{-20pt}
\end{table*}

\section{Detailed Results of JSP}

As shown in Fig.~\ref{fig:detailed_jsp}, JevSched achieves the lowest mean gap to the BKS (8.17\%) and the smallest maximum gap (17.09\%) among the ten methods evaluated on the 30 Lawrence JSP instances. With greedy decoding, LLMCoSolver achieves a lower median gap than JevSched (7.72\% vs 9.86\%), but its mean gap is higher (9.86\% vs 8.17\%), and its maximum gap reaches 52.43\%. JevSched also has the lowest sample standard deviation of instance-level gaps (6.32 percentage points), indicating less variation in solution quality across the 30 instances.

\section{Detailed Results Across Models}
\label{apd:detailed}

\begin{table*}[t]
    \centering
    \fontsize{6.5pt}{7.5pt}\selectfont
    \renewcommand{\arraystretch}{1.05}
    \caption{Detailed JSP results of JevSched with Sys-1 models and LLMs on Lawrence instances la01-la30.}
    \label{tab:model_detailed}
    \begin{tabular*}{\textwidth}{@{}l@{\extracolsep{\fill}}cccccc@{}}
    \toprule
    \textbf{Model}
        & \textbf{10 $\times$ 5}
        & \textbf{10 $\times$ 10}
        & \textbf{15 $\times$ 5}
        & \textbf{15 $\times$ 10}
        & \textbf{20 $\times$ 5}
        & \textbf{20 $\times$ 10} \\
    \midrule
    \multicolumn{7}{@{}l}{\textbf{\textit{Proposed configuration}}} \\
    Jev-1.13.0 & 668.40 (7.82\%) & 960.00 (10.99\%) & 932.60 (1.70\%) & 1114.00 (13.30\%) & 1206.60 (2.04\%) & 1395.80 (13.16\%) \\
    \midrule
    \multicolumn{7}{@{}l}{\textbf{\textit{Online Sys-1 models API}}} \\
    Microsoft-Decision-1 & \underline{664.60} (\underline{7.09\%}) & \textbf{930.80} (\textbf{7.62\%}) & \underline{922.80} (\underline{0.57\%}) & 1102.00 (12.04\%) & 1207.40 (2.11\%) & 1396.80 (13.22\%) \\
    Perplexity-Decider-v1.3 & 669.20 (7.97\%) & 947.20 (9.56\%) & 927.80 (1.17\%) & \underline{1096.80} (\underline{11.55\%}) & 1203.80 (1.81\%) & 1393.80 (\underline{12.98\%}) \\
    Drex-v2.0 & 676.60 (9.13\%) & 958.60 (10.71\%) & \textbf{921.60} (\textbf{0.45\%}) & 1101.40 (12.09\%) & 1205.80 (1.97\%) & \textbf{1373.60} (\textbf{11.36\%}) \\
    Liquid-D1-Ultra & 676.40 (9.07\%) & 957.40 (10.71\%) & 942.20 (2.71\%) & 1103.40 (12.27\%) & 1202.40 (1.78\%) & 1414.00 (14.62\%) \\
    \midrule
    \multicolumn{7}{@{}l}{\textbf{\textit{Online LLMs API}}} \\
    DeepSeek-V4.1-Flash-1017 & 676.40 (9.07\%) & 940.00 (8.66\%) & 923.20 (0.63\%) & \textbf{1089.20} (\textbf{10.79\%}) & \textbf{1189.80} (\textbf{0.65\%}) & \underline{1392.60} (13.01\%) \\
    DeepSeek-V4.1-Flash-1017 (S8) & 807.20 (30.61\%) & 1112.40 (28.93\%) & 1178.80 (28.48\%) & 1452.00 (47.80\%) & 1513.80 (28.50\%) & 1880.40 (52.04\%) \\
    Qwen3.8-flash & 670.75 (7.31\%)\textsuperscript{\dag} & 959.60 (10.96\%) & 927.20 (1.09\%) & 1102.20 (12.15\%) & 1216.00 (2.17\%)\textsuperscript{\dag} & 1401.25 (13.13\%)\textsuperscript{\dag} \\
    Qwen3.8-flash (S8) & 747.20 (20.44\%) & 1090.20 (26.20\%) & 1213.00 (32.26\%) & 1379.60 (40.77\%) & 1479.20 (25.07\%) & 1737.60 (40.90\%) \\
    \midrule
    \multicolumn{7}{@{}l}{\textbf{\textit{Local Sys-1 models deployment}}} \\
    Elephant-1-9B & 675.20 (8.90\%) & \underline{935.60} (\underline{8.18\%}) & 933.60 (1.80\%) & 1102.00 (12.14\%) & 1196.20 (1.21\%) & 1410.20 (14.29\%) \\
    H2O-Lightning-4B & \textbf{664.20} (\textbf{7.03\%}) & 954.40 (10.33\%) & 941.00 (2.61\%) & 1109.00 (12.76\%) & \underline{1195.60} (\underline{1.19\%}) & 1470.20 (19.17\%) \\
    Laya-0.4B & 686.40 (10.71\%) & 974.00 (12.66\%) & 944.20 (2.96\%) & 1173.80 (19.41\%) & 1226.60 (3.79\%) & 1485.20 (20.44\%) \\
    \midrule
    \multicolumn{7}{@{}l}{\textbf{\textit{Local LLMs deployment}}} \\
    Llama-3.1-8B-Instruct & 674.00 (7.55\%)\textsuperscript{\dag} & 937.00 (9.28\%)\textsuperscript{\dag} & 872.00 (1.04\%)\textsuperscript{\dag} & N/A\textsuperscript{\dag} & N/A\textsuperscript{\dag} & N/A\textsuperscript{\dag} \\
    Llama-3.1-8B-Instruct (S8) & 930.60 (50.24\%) & 1671.20 (93.65\%) & 1431.00 (57.61\%)\textsuperscript{\dag} & 1962.25 (96.65\%)\textsuperscript{\dag} & 1671.00 (48.24\%)\textsuperscript{\dag} & 2518.00 (113.10\%)\textsuperscript{\dag} \\
    Qwen-3.5-9B & 724.50 (9.75\%)\textsuperscript{\dag} & 962.75 (12.47\%)\textsuperscript{\dag} & 937.67 (2.66\%)\textsuperscript{\dag} & 1129.33 (14.52\%)\textsuperscript{\dag} & 1172.33 (3.35\%)\textsuperscript{\dag} & 1464.00 (14.20\%)\textsuperscript{\dag} \\
    Qwen-3.5-9B (S8) & 824.60 (33.04\%) & 1147.60 (32.80\%) & 1142.00 (24.51\%) & 1624.20 (65.57\%) & 1599.60 (35.28\%) & 2011.60 (63.00\%) \\
    \bottomrule
    \end{tabular*}

    \vspace{2pt}
    \parbox{\linewidth}{\tiny
    \textsuperscript{\dag} Mean makespan and gap are computed over successfully solved instances only. N/A indicates that no instance in the corresponding size group was successfully solved.}
    
\end{table*}

\begin{figure*}
    \centering
    \includegraphics[width=\linewidth]{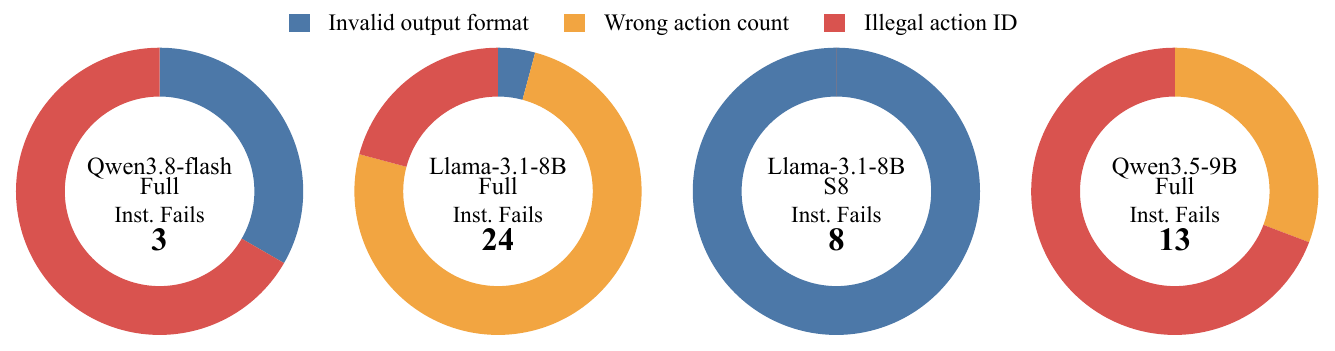}
    \vspace{-15pt}
    \caption{Error type statistics for the four LLM configurations with solving failures in the JSP benchmark.}
    \label{fig:invalid}
    \par\vspace{-15pt}
\end{figure*}

Table~\ref{tab:model_detailed} reports JSP results for six Lawrence instance groups, each containing five instances. Among the eight Sys-1 models, H2O-Lightning-4B achieves the lowest mean makespan and gap on $10\times5$ and $20\times5$, Drex-v2.0 on $15\times5$ and $20\times10$, Microsoft-Decision-1 on $10\times10$, and Perplexity-Decider-v1.3 on $15\times10$. All eight models solve all 30 instances, yielding 240 successful runs out of 240.

Under the full setting, the four LLMs complete 80 of 120 runs. DeepSeek-V4.1-Flash-1017 solves all 30 instances, followed by Qwen3.8-flash with 27, Qwen-3.5-9B with 17, and Llama-3.1-8B-Instruct with 6. Llama-3.1-8B-Instruct solves none of the instances in the $15\times10$, $20\times5$, or $20\times10$ groups. Its overall mean makespan of 838.50 therefore covers only six instances from the other three groups. Under S8, which uses a simplified prompt containing only essential scheduling information, the four LLMs complete 112 of 120 runs. For DeepSeek-V4.1-Flash-1017, which solves all 30 instances under both settings, the mean gap increases in every size group. For example, on $20\times10$ instances, it rises from 13.01\% under the full setting to 52.04\% under S8.

Fig.~\ref{fig:invalid} summarizes the invalid responses observed in the four LLM configurations with solving failures, including formatting errors, incorrect action counts, and illegal action identifiers. Even Qwen3.8-flash occasionally produced invalid scheduling responses, illustrating the difficulty of reliably satisfying the structured action-output requirements.

\end{document}